%% file: root.tex
\pdfoutput=1
\documentclass[letterpaper, 10 pt, journal, twoside]{IEEEtran}
\ifCLASSINFOpdf
\else
\fi

\usepackage{graphics} 
\usepackage{epsfig} 
\usepackage{mathptmx} 
\usepackage{times} 
\usepackage{amsmath} 
\usepackage{amssymb}  
\usepackage[T1]{fontenc}
\usepackage{eso-pic}
\input{preamble}
\usepackage[breaklinks,colorlinks]{hyperref}  

\newcommand\crule[3][black]{\textcolor{#1}{\rule{#2}{#3}}}
\definecolor{fc}{rgb}{0.58, 0.79, 1.00}
\colorlet{fc1}{fc}
\colorlet{fc2}{fc!60}
\colorlet{fc3}{fc!20}

\definecolor{tc1}{rgb}{1, 0, 0}
\definecolor{tc2}{rgb}{0, 0.5, 0}
\definecolor{tc3}{rgb}{0, 0, 1}
\newcommand{\tcrank}[2]{\textcolor{tc#1}{\ifnum#1=1 \textbf{#2}\else #2\fi}}  

\begin{document}
%
\title{Learning Event Perturbation Field for Continuous Event Stream-Based Object Tracking}
%
%
%

\author{Fuling~Lin$^{1}$, Junjie~Ye$^{2}$, Zhiqiang~Chen$^{1}$, Changhong~Fu$^{3}$, and Peng~Lu$^{1}$%
\thanks{Received 20 January 2026; accepted 13 June 2026. Date of publication 2 July
2026; date of current version 9 July 2026. This article was recommended for
publication by Associate Editor S.~Ehsan and Editor A.~Valada upon evaluation of
the reviewers' comments. This work was supported by General Research Fund
under Grant 17204222. \textit{(Corresponding author: Peng Lu.)}}%
\thanks{$^{1}$Fuling Lin, Zhiqiang Chen, and Peng Lu are with the Department of Mechanical Engineering, The University of Hong Kong, Hong Kong SAR, China (e-mail: lupeng@hku.hk).}%
\thanks{$^{2} $Junjie Ye is with the Thomas Lord Department of Computer Science, University of Southern California, Los Angeles, CA 90007, USA.}%
\thanks{$^{3} $Changhong Fu is with the School of Mechanical Engineering, Tongji University, Shanghai 201804, China.}%
\thanks{Digital Object Identifier (DOI): 10.1109/LRA.2026.3709582}%
}
%
%

\markboth{IEEE ROBOTICS AND AUTOMATION LETTERS, VOL. 11, NO. 8, AUGUST 2026}
{Lin \MakeLowercase{\textit{et al.}}: LEARNING EVENT PERTURBATION FIELD FOR CONTINUOUS EVENT STREAM-BASED OBJECT TRACKING} 

%



\maketitle
\AddToShipoutPictureBG*{%
  \AtPageLowerLeft{%
    \put(0,18){%
      \parbox{\paperwidth}{%
        \centering
        \begin{minipage}{\textwidth}
          \centering\scriptsize
          \copyright~2026 IEEE. Personal use of this material is permitted. Permission from IEEE must be obtained for all other uses, in any current or future media, including reprinting/republishing this material for advertising or promotional purposes, creating new collective works, for resale or redistribution to servers or lists, or reuse of any copyrighted component of this work in other works.
        \end{minipage}%
      }%
    }%
  }%
}

\input{sec/0_abstract}


%
\IEEEpeerreviewmaketitle

%
%
%
%
\input{sec/1_introduction}
\input{sec/2_relatedwork}
\input{sec/3_method}
\input{sec/4_experiment}

\input{sec/5_conclusion}


%





\ifCLASSOPTIONcaptionsoff
  \newpage
\fi



\bibliographystyle{IEEEtran}
\bibliography{root}
\end{document}

%% file: preamble.tex
\usepackage{dsfont}
\usepackage{cite}
\usepackage{xspace}
\usepackage{xparse}
\usepackage{booktabs}
\usepackage{multirow}
\usepackage{makecell}
\usepackage{threeparttable}
\usepackage[dvipsnames, table]{xcolor}
\usepackage{pifont}
\usepackage[misc]{ifsym}

\makeatletter
\DeclareRobustCommand\onedot{\futurelet\@let@token\@onedot}
\def\@onedot{\ifx\@let@token.\else.\null\fi\xspace}

\def\etal{\emph{et al}\onedot}
\makeatother

\usepackage{etoolbox}
\AtEndPreamble{
    \usepackage[capitalize]{cleveref}
    \crefname{section}{Section}{Sections}
    \Crefname{section}{Section}{Sections}
    \crefname{table}{Table}{Tables}
    \Crefname{table}{Table}{Tables}
    \crefname{equation}{}{}
    \Crefname{equation}{}{}
}

\makeatletter
\let\NAT@parse\undefined
\makeatother

%% file: sec/0_abstract.tex
\begin{abstract}

Event-based cameras offer promising potential for object tracking due to their high temporal resolution and low latency.
However, the sparse and asynchronous nature of event streams makes it nontrivial to construct effective representations for event-only tracking.
Existing methods predominantly rely on handcrafted event encodings, which are agnostic to downstream tracking objectives and often fail to fully exploit the temporal structure of events.
In this work, we show that variations in tracking objectives fundamentally affect how event information should be represented, motivating the need for a task-adaptive event representation.
We propose a novel Event Perturbation Field (EPF), a learnable and stackable event representation that enables end-to-end optimization of event features for object tracking.
EPF models raw events as a learnable event vector field, capturing temporal perturbations in a flexible and objective-aware manner.
To demonstrate the effectiveness of EPF for continuous event stream-based object tracking, we develop a transformer-based tracking framework that directly bridges raw event streams and target state prediction.
Comprehensive experiments validate the advantages of EPF, and our tracker achieves state-of-the-art performance on multiple challenging event-based benchmarks.
Video demos and code are
available at: \url{https://epft.github.io/}.

\end{abstract}

%% file: sec/1_introduction.tex
\section{Introduction}
\label{sec:intro}

\IEEEPARstart{R}ecently, event cameras have emerged as alternative vision sensors that capture the brightness changes at each pixel asynchronously. Unlike conventional cameras, event cameras capture a continuous stream of data at microsecond resolution that is highly responsive to dynamic scenes~\cite{Gallego2020TPAMI_EventCamera}. Their unique characteristics, such as low latency and high dynamic range (HDR), make them suitable for various visual tasks~\cite{Gehrig2023CVPR_RVT, Gehrig20213DV_E-RAFT, Chen2024CVPR_EventSAM, Klenk20243DV_DEVO, Zhang2021ICCV_FE108}, especially in degraded conditions like high-speed motion and low-light scenes. 

A representative application for dynamic scene analysis is event-based object tracking, which aims to estimate the position and size of an arbitrary target in a visual data stream. 
Most event-based object tracking methods~\cite{Zhang2021ICCV_FE108, Zhang2023CVPR_AFNet, Wang2023TCyber_VisEvent} convert events into various handcrafted structured representations, facilitating integration with frame-based tracking paradigms~\cite{Yan2021ICCV_STARK, Mayer2022CVPR_ToMP, Chen2023CVPR_SeqTrack}. 
Although these methods have shown promising results, fixed event transformations hinder the optimization of event representations through deep learning and limit the flexibility in encoding raw events, thereby impairing the tracking performance.
Moreover, existing event-only trackers differ in how the temporal reference of an event stream is defined.
Some trackers~\cite{Zhang2021ICCV_FE108, Zhu2022NeurIPS_GKB} focus on tracking the target at the beginning of the event stream, while others focus on the terminal state~\cite{Chen2020AAAI_TSLTD, Zhang2023CVPR_AFNet}. 
This inconsistency reveals an inherent ambiguity in event-only tracking and motivates the need for a clear definition of tracking modes.

To better integrate event representations with the object tracking task, some approaches treat events as graph nodes~\cite{Zhu2022NeurIPS_GKB} or spike signals~\cite{Zhang2022CVPR_STNet} and employ graph neural networks (GNNs) or spiking neural networks (SNNs), respectively, to learn the spatiotemporal patterns of events. 
However, GNN-based methods require careful design of graph structures and the selection of key events, while SNNs necessitate a specialized differentiable formulation of spiking dynamics~\cite{Huh2018NeurIPS_SNN}.
These limitations motivate us to develop a novel event representation for object tracking that can be learned end-to-end and adapt to different tracking modes to yield optimal representations.

This work aims to leverage the spatiotemporal features of events and focuses on end-to-end learning-based object tracking that relies solely on event data. 
Motivated by the ambiguity in tracking objectives, we refine the definition of event-based object tracking to better describe the task. 
To ensure that event data can be effectively integrated into an end-to-end tracking framework and that task-optimal event representations can be learned from large-scale data, we propose a novel event representation termed \textit{Event Perturbation Field} (EPF). 
From the perspective of the event field~\cite{Gehrig2019ICCV_EST}, EPF can be viewed as a learnable event vector field, in which each local event stream induces a perturbation on a learnable field state to encode its temporal dynamics.
Its learnable and stackable architecture allows optimal event representations to be learned through end-to-end training of dedicated networks.
We further develop a transformer-based tracking framework, named EPF Transformer (EPFT), to demonstrate the effectiveness of EPF in event-based object tracking. 
The proposed EPFT tracker can directly process raw event data and capture rich spatiotemporal features, facilitating seamless information flow between the raw events and target state in an end-to-end manner. 
In summary, the contributions of this work are as follows:

\begin{itemize}
    \item A novel EPF is proposed as a learnable representation with a stackable architecture for irregular event data. Given the clarified tracking objectives through temporal focus disambiguation, EPF learns optimal encodings tailored to different tracking modes.

    \item A transformer-based tracking framework is proposed to enable end-to-end training directly from raw events. The streamlined architecture facilitates the capture of rich spatiotemporal features and correlation modeling between different segments of the event stream.

    \item Extensive experiments on three challenging event-based tracking benchmarks demonstrate the superiority of the proposed EPFT over state-of-the-art methods, validating the effectiveness of the EPF representation.
\end{itemize}

%% file: sec/2_relatedwork.tex
\section{Related Work}
\label{sec:relatedwork}

\subsection{Event-Only-Based Object Tracking}
Driven by the high temporal resolution and low latency of event cameras~\cite{Gallego2020TPAMI_EventCamera}, event-based object tracking has attracted increasing attention, especially for fast-moving objects in challenging scenarios with motion blur and high dynamics.
Early event-based tracking approaches largely adapt classical computer vision techniques, such as probabilistic clustering~\cite{Piatkowska2012CVPRW_GMM}, motion estimation~\cite{Mitrokhin2018IROS_TimeImage}, and a support vector machine classifier~\cite{Ramesh2018BMVC_e-TLD}, to process asynchronous event streams.

In recent years, deep learning techniques have shown significant advantages in event-based object tracking.
Li and Shi~\cite{Li2019Frontiers_CF} converted events into frame-based inputs and applied a pretrained network to extract features, which are then used to train a correlation filter for object state estimation.
Chen \etal~\cite{Chen2020AAAI_TSLTD} introduced an end-to-end retinal motion regression network (RMRNet) that encodes events into time-surface frames with linear time decay (TSLTD) and regresses object motions for tracking.
Zhang \etal~\cite{Zhang2021ICCV_FE108} designed a tailored edge attention block to extract event features and trained a bounding-box regressor and classifier for target tracking.
Tang \etal~\cite{Tang2026PR_COESOT} adopted a Transformer-based architecture to learn spatiotemporal feature representations and performed target localization via a tracking head.

An important observation is that existing event-only tracking methods define their tracking objectives ambiguously with respect to the temporal alignment of event streams.
For example, FENet~\cite{Zhang2021ICCV_FE108} estimates the object state at the beginning of the stream, while RMRNet~\cite{Chen2020AAAI_TSLTD} estimates it at the end.
This inconsistency motivates the need for a clear definition of tracking modes in event-only object tracking.

\subsection{Event Representations for Object Tracking}
The representation of event streams plays a critical role in event-based tracking, as it determines what spatiotemporal information is preserved and how it is encoded for downstream tracking algorithms.
Most event-based trackers build upon handcrafted encodings, such as event count images~\cite{Mitrokhin2018IROS_TimeImage}, timestamp images~\cite{Mitrokhin2018IROS_TimeImage}, time surface~\cite{Chen2020AAAI_TSLTD}, voxel grid~\cite{Tang2026PR_COESOT, Wang2024CVPR_EventVOT}, and event aggregation~\cite{Zhang2021ICCV_FE108}.
These transformations convert asynchronous events into structured representations, making them compatible with convolutional neural network architectures.

Compared to manually designed encoding approaches, deep learning can more effectively capture complex spatiotemporal patterns from raw event streams and integrate them more seamlessly with downstream tracking objectives.
More recent work has explored specialized deep learning architectures for processing event streams.
Wang \etal~\cite{Wang2024CVPR_EventVOT} performed graph-based representation learning from event streams and integrated the learned graph structural information into a visual backbone to construct an event-based tracker.
Despite their effectiveness in modeling irregularly distributed events, graph-based methods face challenges in designing graph structures and downsampling strategies to ensure the propagation and retention of information.
Zhang \etal~\cite{Zhang2022CVPR_STNet} developed a spiking transformer network that leverages spiking neural networks (SNNs) to simulate the biological process of information transmission through spiking neurons for processing event data.
Although the operational mechanism of SNNs is well-suited to asynchronous data, the non-differentiable spiking response poses difficulties for network training.

While the event spike tensor (EST)~\cite{Gehrig2019ICCV_EST} models event streams as scalar event fields with learnable kernel functions, its scalar field formulation imposes critical constraints: it can only learn a single kernel function, requires manually designed measurement functions, and suffers from a fundamental trade-off where finer temporal binning for higher-dimensional embeddings leads to event sparsity within each bin.
Unlike EST, which focuses on object recognition and optical flow estimation, EPF targets continuous event stream-based object tracking, where the temporal reference of an event segment affects the target state.
Going beyond the restricted scalar formulation, we propose EPF, a learnable and stackable vector-field representation for event streams that supports temporally focused tracking objectives.

%% file: sec/3_method.tex
\section{Method}
\label{sec:method}

\subsection{Event Data}

Within a specified time interval $\Delta t$, all triggered events form an event stream or segment $E_{t\rightarrow t+\Delta t} = \{(x, y, t, p)_{k}\}_{k=1}^{N}$.
Each event is a tuple that encapsulates information regarding its pixel position $(x, y)$, trigger timestamp $t$, and a binary polarity value $p$ indicating a positive or negative brightness change.
An event segment between two consecutive frames $I_{f}$ and $I_{f+1}$ is denoted as $E_{f\rightarrow f+1}$ for conciseness.

\subsection{Temporal Disambiguation in Continuous Stream Tracking}

\begin{figure}[t]
	\centering
	\includegraphics[width=0.7\columnwidth]{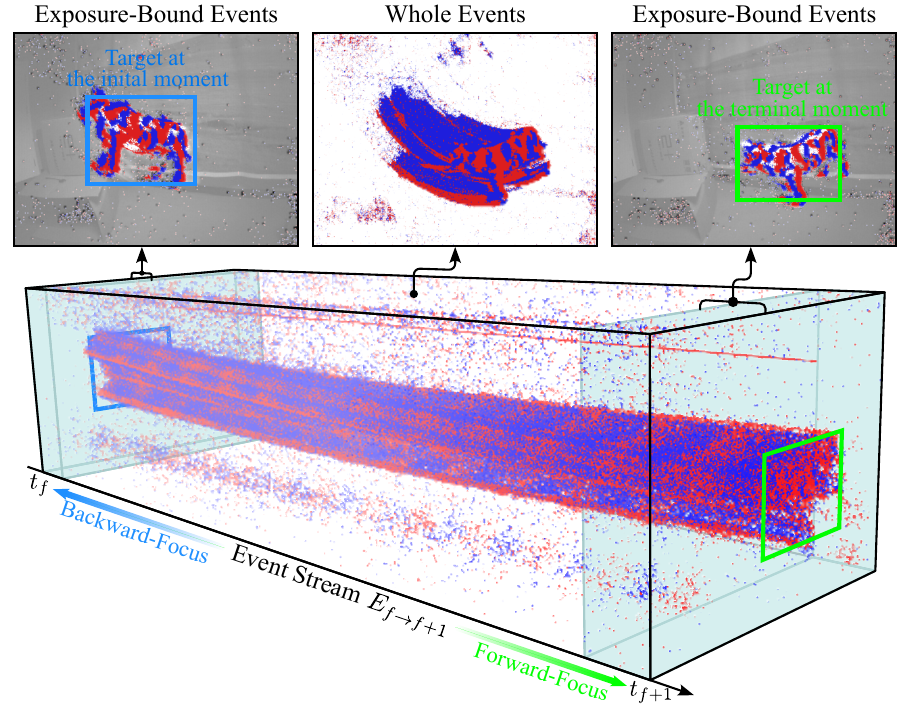}
	\caption{
        Temporal ambiguity in continuous event stream-based object tracking.
        Exposure-bound snapshots neglect temporal information, while continuous streams preserve richer spatiotemporal cues but require explicit temporal focus disambiguation via backward- and forward-focus modes.
    }
	\label{fig:comp_bp_fp}
	\vspace{-12pt}
\end{figure}

Visual object tracking is commonly defined as the task of estimating the target state $\mathbf{s}_{f}$, including its position and size at the timestamp $t_f$. 
As illustrated in Fig.~\ref{fig:comp_bp_fp}, event-based object tracking can also be performed by utilizing events only within frame exposure intervals, following image-like tracking paradigms.
However, those approaches overlook the continuous and sequential nature of event streams, which can significantly impair tracking performance.

This work focuses exclusively on continuous event stream-based object tracking, leveraging the complete stream $E_{f\rightarrow f+1}$ spanning the full inter-frame interval to preserve richer spatiotemporal cues.
The continuous accumulation of events introduces spatial blur, necessitating explicit temporal focus of the target state.
Therefore, we define two modes, \textit{backward-focus (BF)} and \textit{forward-focus (FF)}, as shown in Fig.~\ref{fig:comp_bp_fp}.
These modes explicitly target the initial state $\mathbf{s}_f$ and terminal state $\mathbf{s}_{f+1}$, respectively, thereby defining unambiguous tracking objectives over continuous event streams.
With this explicit temporal reference, the operating mode can be selected according to the tracking objective: BF associates the output with the initial moment of the event segment, such as synchronization with a preceding discrete-time \mbox{observation~\cite{Zhang2021ICCV_FE108}}, whereas FF reports the terminal target state after processing the \mbox{segment~\cite{Wang2025arXiv_SlowFast}}.
This distinction also clarifies how each event segment should be interpreted: FF prioritizes recent events, whereas BF requires preserving initial temporal information.
This temporal focus disambiguation fundamentally affects the utilization of event information, underscoring the need to properly leverage the spatiotemporal nature of event representations.

\subsection{Event Perturbation Field}

In this work, we propose the EPF to capture the temporal dynamics underlying events via an attention mechanism.
It is a core element for building a tracker based solely on events. 
Unlike the conventional multi-head attention~\cite{Vaswani2017NeurIPS_Transformer}, which is readily applicable to structured data, EPF is specifically designed for processing irregular event data and facilitates its seamless conversion into a structured representation.

\subsubsection{Pixel-Wise EPF}
Considering the spatiotemporal locality inherent in events, we first consider the subset of events occurring at pixel position $\mathbf{p}_{i,j}=(x_i, y_j)$, denoted as $\left\{\mathbf{e}_{k} \vert (x, y)=\mathbf{p}_{ij}\right\}_{k=1}^{n}$, where a raw event is represented by a two-dimensional vector $\mathbf{e}=[t, p]$. 
To capture event features, a learnable embedding is proposed as a pixel-wise probe token $\mathbf{g}\in\mathbb{R}^{1\times D_e}$.
The initial probe token acts as an inserted probe in the high-dimensional latent space to sense perturbations, \textit{i.e.}, event-induced changes of the probe state, caused by local asynchronous events.
The perturbed probe state $\mathbf{g}'$ then serves as the latent state of the local event field and is modeled by pixel-wise attention (PWA) as:
\begin{equation}\label{eq:pwa}
	\mathbf{g}'
	= \text{PWA}\left(\mathbf{g}, \{\mathbf{e}_{k}\vert \mathbf{p}_{ij}\}_{k=1}^{n}\right)
	= \sum_{k=1}^{n}
	\frac{\exp(\mathbf{g} \mathbf{k}_{k}^{\top})}{\sqrt{D_e}\sum\limits_{j=1}^{n}\exp(\mathbf{g} \mathbf{k}_{j}^{\top})}
	\mathbf{v}_{k} ,
\end{equation}
where $\text{$\mathbf{k}_k, \mathbf{v}_k$}\in\mathbb{R}^{1\times D_e}$ are keys and values of the event vector $\mathbf{e}_k$ through trainable linear transformations. This operation can also be easily extended to multi-head attention as in~\cite{Vaswani2017NeurIPS_Transformer}.

\begin{figure*}[!t]
	\centering
	\includegraphics[width=0.8\textwidth]{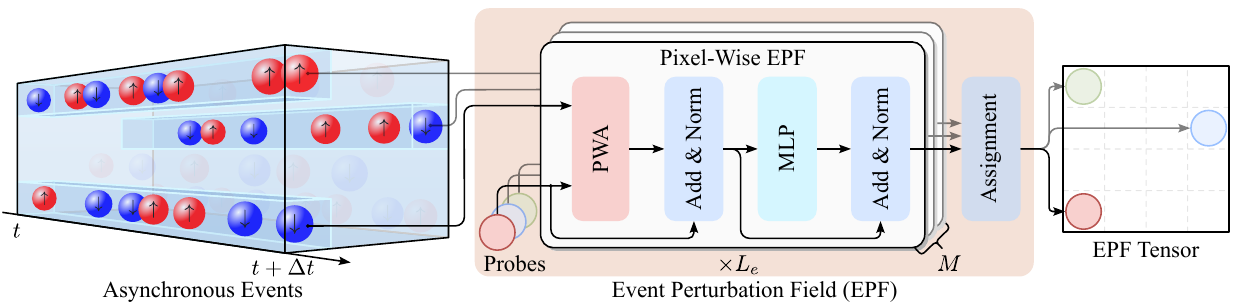}
	\caption{
        EPF is a learnable and stackable event representation that unifies feature extraction from raw asynchronous events with a structured representation.
    }
	\label{fig:epf}
	\vspace{-14pt}
\end{figure*}

As shown in \cref{fig:epf}, the pixel-wise EPF comprises alternating layers of PWA and multi-layer perceptron (MLP) blocks. 
After each block, a residual connection is employed, followed by layer normalization (LN). 
The MLP block consists of two linear projections with a GeLU activation.
The state associated with the probe token at the output of the pixel-wise EPF serves as a dense representation for events at the same position, encoding the temporal dynamics of events and enabling processing of variable-length event sequences.

\subsubsection{Spatial EPF}

For an event segment with $N$ events where they occur at $M$ unique pixel positions, we can partition these events into $M$ subsets by their positions
$
	\{\mathbf{e}\}^{N}
	=
	\{\mathbf{e}_{k}\}_{k=1}^{N}
	=
	\bigcup_{m=1}^{M} \{\mathbf{e}_{m,k}\vert \mathbf{p}_{m}\}_{k=1}^{N_m} ,
$
where the total count of events $N=\sum_{m=1}^{M}N_m$. Here we denote $m$ to index the occurring pixel position, which can be readily mapped to the actual spatial coordinates. By applying the pixel-wise EPF to each subset at the corresponding pixel position, we obtain $M$ perturbation embeddings. 
These embeddings are then organized into a tensor according to their spatial coordinates, forming a structured representation. 

In practice, running the pixel-wise EPF independently at all occurring positions is computationally expensive. We therefore propose a new scatter attention (ScA) to efficiently compute the spatial EPF by extending PWA from a single event subset to all active pixel positions in parallel. The embeddings are calculated as $\left[\mathbf{g}_{1}', \dots, \mathbf{g}_{M}'\right] = \text{ScA}(\mathbf{G}, \{\mathbf{e}\}^{N})$:
\begin{equation}\label{eq:ea}
    \text{ScA}(\mathbf{G}, \{\mathbf{e}\}^{N})
    = \sideset{}{_{\text{sc}}}\sum\limits^{M}
    \frac{
        \exp\left(\left(\mathbf{B}\mathbf{G}\odot\mathbf{K}\right)\mathds{1}^{\top}\right)
    }{
        \sqrt{D_e}\sideset{}{_{\text{sc}}}\sum\limits^{M} \exp\left(\left(\mathbf{B}\mathbf{G}\odot\mathbf{K}\right)\mathds{1}^{\top}\right)
    }
    \mathbf{V} ,
\end{equation}
where $\sum\nolimits_{\text{sc}}$ denotes the scatter summation with coordinate correspondence and $\odot$ is the Hadamard product. $\mathbf{K}, \mathbf{V}\in\mathbb{R}^{N\times D_e}$ are the concatenated keys and values matrices of all event vectors, respectively. 
$\mathbf{G}=\text{Concat}(\mathbf{g}_1, \mathbf{g}_2, \cdots, \mathbf{g}_M)\in\mathbb{R}^{M\times D_e}$ is the concatenated embedding and $\mathds{1}\in\mathbb{R}^{1\times D_e}$ is a vector of ones.
$\mathbf{B}\in\mathbb{R}^{N\times M}$ is a binary matrix that indicates the perturbation positions of events, \textit{i.e.}, reverse coordinate correspondence. Note that ScA will return $M$ perturbation embeddings in a parallelized manner, and it is equivalent to the pixel-wise EPF when $M=1$. 

Based on ScA, multiple EPF layers can be stacked to iteratively refine the perturbed probe states.
The updated state from one layer is reused as the probe of the next layer, allowing the probe to repeatedly sense event-induced perturbations from its local event subset and progressively capture higher-order temporal patterns.
The spatial EPF with $L_e$ stacked identical layers is computed as follows:
\begin{equation}\label{eq:epf}
	\begin{aligned}\relax
		&[\mathbf{g}_{1,l-1}', \mathbf{g}_{2,l-1}', \cdots, \mathbf{g}_{M,l-1}'] = \text{ScA}(\mathbf{G}_{l-1}, \{\mathbf{e}\}^{N}) ,
		\\&\mathbf{G}_{l-1}' = \text{Concat}(\mathbf{g}_{1,l-1}', \mathbf{g}_{2,l-1}', \cdots, \mathbf{g}_{M,l-1}') ,
		\\&\mathbf{G}_{l-1}'' = \text{LN}(\mathbf{G}_{l-1}' + \mathbf{G}_{l-1}) ,
		\\&\mathbf{G}_{l} = \text{LN}\left(\text{MLP}(\mathbf{G}_{l-1}'') + \mathbf{G}_{l-1}''\right) ,
	\end{aligned}
\end{equation}
where $\mathbf{G}_{l}$ is the perturbation embedding at the $l$-th layer ($l=1,2,\cdots, L_e$).
After the final layer, the EPF tensor~$\mathbf{E}\in{}$\allowbreak$\mathbb{R}^{D_e\times H\times W}$ is assembled by placing each row $\mathbf{g}_{m,L_e}$ of $\mathbf{G}_{L_e}$ back to its corresponding spatial position $\mathbf{p}_m$, \textit{i.e.},~$\mathbf{E}_{\mathbf{p}_m}=$\allowbreak$\mathbf{g}_{m,L_e}$, while inactive positions are kept as zero vectors. Consequently, $\mathbf{E}$ forms the structured event representation.
Notably, EPF jointly encodes all events within a finite interval and produces one structured tensor per segment, rather than requiring high-frequency event-by-event processing.

\subsubsection{Transformations}
From the perspective of EST~\cite{Gehrig2019ICCV_EST}, the response generated by multiple events at the same location can be interpreted as a weighted sum of kernel responses modulated by scalar measurements.
In the scalar case of EPF at a single spatial location ($D_e=1$), \cref{eq:pwa} can be rewritten in the same form. Specifically, the vector quantities $\mathbf{g}', \mathbf{g}, \mathbf{k}_k$, and $\mathbf{v}_k$ reduce to scalars $\mathrm{g}', \mathrm{g}, \mathrm{k}_k$, and $\mathrm{v}_k$, respectively, and the factor $\sqrt{D_e}$ becomes $1$. Therefore, \cref{eq:pwa} can be rewritten in scalar form as:
\begin{equation}\label{eq:pwa2}
	\begin{aligned}
		\mathrm{g}'
		\!\!\! &= \!\!\!\! \sum_{k=1}^{n} \!\!
		\frac{\exp(\mathrm{g} \mathrm{k}_{k})}{\sum\limits_{j=1}^{n}\!\!\exp(\mathrm{g} \mathrm{k}_{j})}
		\!\! \mathrm{v}_{k}
		\!\!\! = \!\!\! \sum_{k=1}^{n} \!\!
		\frac{1}{\mathrm{E}}\exp\!\left(\mathrm{g}L_{\mathrm{k}}(t_k,\! p_k)\right) L_\mathrm{v}(t_k,\! p_k)\!\ ,
	\end{aligned}
\end{equation}
where $\mathrm{E}=\sum_{j=1}^{n}\exp(\mathrm{g} \mathrm{k}_{j})$ is the normalization factor, and $\mathrm{k}_{k}=L_k(t_k,p_k)$ and $\mathrm{v}_k=L_v(t_k,p_k)$ denote the scalar key and value generated from the event $\mathbf{e}_k=[t_k,p_k]$ through the learnable transformations $L_k$ and $L_v$, respectively.
This scalar form shows that EPF can be interpreted as a weighted sum of kernel responses $L_v(t_k,p_k)$, where the weight of each event is determined by the measurement term $\frac{1}{E}\exp\left(gL_k(t_k,p_k)\right)$.
Within EST, the measurement function is manually selected based on prior knowledge and task-specific requirements, while a single kernel is learned.
The embedding dimension of EST for the entire event stream is controlled by the number of discretized temporal bins.
In contrast, EPF allows both the measurement and kernel components to be directly learned from raw event data.
When $D_e \geq 2$, continuing from \cref{eq:pwa2}, we observe that EPF learns multiple pairs of measurement and kernel functions, allowing the event encoding dimension to extend beyond the constraints of discretized temporal bins.

\subsection{EPF Transformer Tracking}\label{subsec:epft}

\begin{figure}[t]
	\centering
    \includegraphics[width=0.72\columnwidth]{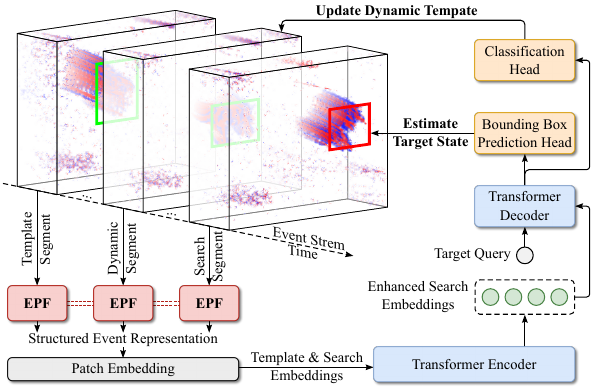}
	\caption{
    EPFT processes events through the proposed EPF to construct structured representations.
    These representations are passed through a transformer-based encoder-decoder architecture, where the encoder captures global contextual features, and the decoder refines the target query for a precise bounding box prediction. A classification head is utilized to update the dynamic template segment online.
    } 
	\label{fig:overview}
	\vspace{-12pt}
\end{figure}

Given the powerful relational modeling capabilities of transformers, we adopt an encoder-decoder architecture.
For event-only tracking, the input tokens are constructed by encoding raw event segments with the proposed learnable EPF representation, without converting events into frame inputs or using a CNN image backbone as in RGB-based transformer trackers such as \mbox{STARK~\cite{Yan2021ICCV_STARK}}.
EPFT therefore enables direct learning from raw event streams and establishes a seamless association between raw events and target-state prediction.
\cref{fig:overview} illustrates the overall architecture of the proposed EPFT tracker for event-only object tracking.

\subsubsection{Input}
EPFT takes a triplet of event segments as input: the initial template $E_{0\rightarrow 1}$ specifies the target, the dynamic template provides an online target reference, and the search segment $E_{f\rightarrow f+1}$ is used for localization.
Each segment is processed by the $L_e$-layer EPF into a structured tensor, resized by bilinear interpolation, and then patch-embedded as transformer tokens.

\subsubsection{Encoder}
The encoder of EPFT follows the standard vision transformer (ViT) encoder~\cite{Dosovitskiy2021ICLR_ViT}, with a linear projection appended to its final encoder layer. The encoder processes patch embeddings of event features and outputs their corresponding visual features with global contextual information. 
Only the enhanced visual features of the search region are used as decoder memory keys and values.

\subsubsection{Decoder}
The decoder of EPFT is a standard transformer decoder structure~\cite{Vaswani2017NeurIPS_Transformer}. Different from the original transformer, our decoder only decodes a target query aimed at estimating the target state. In the encoder-decoder attention, the extracted features of the search region are integrated into the target query, allowing the query to attend to all positions in the search features from the encoder. 

\subsubsection{Bounding Box Prediction Head}
To predict the target state robustly, we adopt a corner prediction head~\cite{Yan2021ICCV_STARK}.
By calculating the expected locations of the corner points from these probability distributions, the target bounding box $\hat{\mathbf{s}}$ can be inferred.

\subsubsection{Classification Head}
The classification head is designed to estimate the probability of target presence $\hat{P}$ in the current event segment. 
We use the output from the decoder to feed into a multi-layer perceptron, followed by a sigmoid activation to estimate the probability.
If this probability exceeds a threshold, the predicted bounding box is used to crop a target region of template size from the frame, which is then used to update the dynamic template.

\subsection{EPFT Training}
The proposed EPFT is trained end-to-end.
To prevent the classification head from impairing the bbox prediction accuracy, we adopt a two-stage training strategy. In the first stage, the EPFT is trained without the classification head. The loss function at this stage is a combination of the generalized intersection over union loss~\cite{Rezatofighi2019CVPR_GIoU} and $\ell_1$ loss:
\begin{equation}
	\begin{aligned}
		\mathcal{L}_{\text{bbox}} = 
		\lambda_{\text{giou}}\mathcal{L}_{\text{giou}}(\mathbf{s}, \hat{\mathbf{s}})
		+ 
		\lambda_{\ell_1}\mathcal{L}_{\ell_1}(\mathbf{s}, \hat{\mathbf{s}}) \ ,
	\end{aligned}
\end{equation}
where $\mathbf{s}$ and $\hat{\mathbf{s}}$ are the groundtruth and predicted bounding boxes, respectively. $\lambda_{\text{giou}}$ and $\lambda_{\ell_1}$ are scalar weights. In the second stage, we freeze all parameters except those in the classification head and optimize the model with the binary cross-entropy loss:
\begin{equation}
	\begin{aligned}
		\mathcal{L}_{\text{cls}} = P\log(\hat{P}) + (1 - P)\log(1 - \hat{P}) \ ,
	\end{aligned}
\end{equation}
where $P$ and $\hat{P}$ are the groundtruth label and the predicted probability, respectively. 
Following the temporal focus defined above, the target state used for bounding box supervision depends on the selected tracking mode.
In the BF mode, when the search segment is $E_{f\rightarrow f+1}$, the corresponding bounding box is defined as $\mathbf{s}_{f}$. 
In contrast, for the FF mode, the groundtruth bounding box is set to $\mathbf{s}_{f+1}$, aligning with the goal of predicting the target state at the terminal moment.
Evaluation follows the same mode-specific definition.

%% file: sec/4_experiment.tex
\section{Experiments}
\label{sec:exp}

\subsection[Experimental Setup]{Experimental Setup}

\subsubsection[Implementation Details]{Implementation Details}

\paragraph{Model}
We develop two model variants, referred to as EPFT-S and EPFT. EPFT-S serves as a baseline that does not use the dynamic template segment as input, and EPFT represents the full model as described in \cref{subsec:epft}.
The spatial size of the template and search event segments is set to 128$\times$128 and 256$\times$256, respectively, corresponding to $\text{2}^\text{2}$ and $\text{4}^\text{2}$ times the target bounding box size.
The EPF depth $L_e=\text{3}$ and embedding dimension $D_e=\text{9}$.
We adopt ViT-Base~\cite{Dosovitskiy2021ICLR_ViT} with a 16$\times$16 patch size as our encoder architecture and initialize it with the MAE~\cite{He2022CVPR_MAE} pre-trained parameters.
The decoder has 2 identical transformer blocks where the hidden size is 256 with 8 attention heads, and the feedforward network contains 1024 hidden units.
The classification head is composed of an LN followed by a 3-layer MLP, with 256 units in each layer.

\paragraph{Training}
We implement our framework in Python 3.11 and PyTorch 2.0.1~\cite{Paszke2019NeurIPS_PyTorch} and support the training of EPFT-S and EPFT with raw event streams in a batch manner.
The models are trained on 4$\times$NVIDIA RTX 4090 GPUs with a total batch size of 8 event-segment pairs/triplets.
EPFT-S is trained for 200 epochs in a single stage, while EPFT is trained for 200 epochs for box prediction in the first stage and 20 epochs for classification in the second stage.
For EPFT-S, each epoch consists of $\text{3}\times\text{10}^{\text{4}}$ event segment pairs, whereas EPFT uses $\text{6}\times\text{10}^{\text{4}}$ triplets per epoch.
We adopt the AdamW~\cite{LoshchilovICLR_AdamW} optimizer with a weight decay of $\text{10}^{-\text{4}}$, a learning rate of $\text{10}^{-\text{5}}$ for the encoder, and $\text{10}^{-\text{4}}$ for the remaining modules.
The learning rate decays by a factor of 10 after 150 epochs in the first stage and after 10 epochs in the second stage. The loss weights are $\lambda_{\text{giou}}=\text{5}$ and $\lambda_{\ell_1}=\text{2}$.

\paragraph{Tracking}
\input{table/overall_fe108}
\input{table/overall_visevent}
The confidence threshold for dynamic template update is set to 0.8, and the dynamic template update interval $T$ is set to 20 times the duration of the event segment by default.
All experiments are conducted on a workstation equipped with an NVIDIA RTX 4090 GPU.

\subsubsection[Datasets]{Datasets}
We evaluate EPFT on three challenging event-based tracking benchmarks: \mbox{FE108~\cite{Zhang2021ICCV_FE108}} emphasizes DAVIS346 sequences under low-light and HDR conditions; \mbox{VisEvent~\cite{Wang2023TCyber_VisEvent}} features visible-event tracking in fast-motion and cluttered scenes; and \mbox{COESOT~\cite{Tang2026PR_COESOT}} provides large-scale category diversity, containing 1355 sequences over 90 object categories.
Unless otherwise specified, training uses the official training splits of these benchmarks.

\subsubsection[Evaluation Metrics]{Evaluation Metrics}
We report the area under the curve (AUC) of success plots, precision rate (PR) at a 20-pixel center-error threshold, and normalized precision rate (NPR)~\mbox{\cite{Muller2018ECCV_TrackingNet}}, which normalizes center error by the ground-truth target size to reduce sensitivity to scale variation.
Methods are grouped as FF or BF according to their event-stream usage and temporal alignment, and the top three results are marked in \mbox{\tcrank{1}{red}}, \mbox{\tcrank{2}{green}}, and \mbox{\tcrank{3}{blue}}, respectively.

\subsection{Comparisons on Event-Based Benchmarks}

\input{table/overall_coesot}

\cref{tab:fe108,tab:visevent,tab:coesot} compare EPFT against benchmark-specific baselines, and results for methods that cannot be faithfully reproduced due to insufficient implementation details are taken from the corresponding benchmark or original papers.
A hyphen in the tables indicates unavailable values from the corresponding sources.
Across these three benchmarks, our EPFT achieves the best overall tracking performance, followed by EPFT-S.
On FE108~\cite{Zhang2021ICCV_FE108}, compared with event-based GKB~\cite{Zhu2022NeurIPS_GKB} and FENet~\cite{Zhang2021ICCV_FE108}, our EPFT improves the AUC by 9.0\% and 11.9\%, respectively, and also achieves the highest reported NPR. This improvement over aggregation- and graph-based trackers indicates that EPF better preserves event cues under low-light and HDR conditions.
On VisEvent~\cite{Wang2023TCyber_VisEvent}, cluttered backgrounds make object tracking more difficult than on FE108, leading to lower absolute scores for all trackers. Even under this more challenging setting, our EPFT attains the best AUC, NPR, and PR in both BF and FF modes, outperforming event-based HDETrack~\cite{Wang2024CVPR_EventVOT} and STNet~\cite{Zhang2022CVPR_STNet} by 7.8\% and 9.6\% in AUC, and surpassing HDETrack and \mbox{OSTrack~\cite{Ye2022ECCV_OSTrack}} by 8.7\% and 11.6\% in NPR, respectively.
On COESOT~\cite{Tang2026PR_COESOT}, our EPFT achieves the best AUC, PR, and NPR, outperforming strong event-based trackers SlowTrack~\cite{Wang2025arXiv_SlowFast} and HDETrack~\cite{Wang2024CVPR_EventVOT} by 8.7\%/9.5\%/11.0\% and 7.4\%/7.9\%/9.8\% in AUC/NPR/PR, respectively. These gains suggest that learning EPF from raw events helps EPFT better handle COESOT's category-diverse targets than SlowTrack and HDETrack, two transformer-based trackers that still rely on handcrafted event representations.

\subsection{Ablation Study of Event Representations}
\input{table/representations}

In the proposed EPFT learning framework, we also developed a specialized toolkit to efficiently implement various event field-based representations~\cite{Gehrig2019ICCV_EST} for raw events. 
This eliminates the need for tedious and cumbersome pre-processing steps. 
To assess the effect of event representations within the same tracking framework, we train different EPFT-S variants using EPF and 9 other representation types solely on the training split of FE108, and evaluate them on its test set under the FF mode.
The settings of these representations are presented in~\cref{tab:repre}.
$B_T$ and $D_e$ denote the number of temporal bins and the event embedding dimension, respectively.

We evaluate TSLTD~\cite{Chen2020AAAI_TSLTD} in EPFT-S under three variants: TSLTD-EB (exposure-bound events), TSLTD-R (linear rise kernel), and TSLTD (linear decay kernel).
TSLTD-EB performs worst, showing that restricting events to exposure windows limits tracking.
TSLTD outperforms TSLTD-R under the FF mode, as its decay kernel prioritizes recent events, which aligns with FF's objective of predicting the latest target state.
Conversely, when we evaluate TSLTD under the BF mode, its AUC drops from 63.0 to 58.8, further confirming that the alignment between representation design and operating mode is critical for performance.
The results obtained from handcrafted representations demonstrate that achieving improved performance requires careful kernel and measurement tuning, underscoring their inflexibility.
Beyond accuracy, \cref{tab:repre} also reports the learnable parameter count and the latency of the event embedding module within the proposed toolkit.
Compared with \mbox{EST~\cite{Gehrig2019ICCV_EST}}, EPF attains higher accuracy with substantially fewer learnable parameters, and compared with handcrafted representations such as \mbox{aggregation~\cite{Zhang2021ICCV_FE108}} and \mbox{voxel~\cite{Zhu2019CVPR_Voxel}}, EPF achieves higher accuracy with lower measured embedding latency.
These results indicate that EPF provides a favorable accuracy-efficiency trade-off while replacing fixed handcrafted event encodings with a lightweight learnable representation.

\subsection{Parameter Analysis of EPF}

To analyze the impact of EPF parameters, we train different EPFT-S variants on FE108 under the FF mode.
The parameters include: (A) the number of stacked layers $L_{e}$, (B) the event embedding dimension $D_{e}$, (C) the number of attention heads $N_{\rm att}$, and (D) the MLP expansion ratio $r_{\rm mlp}$, which controls the hidden size of the MLP block in EPF relative to $D_e$.
As shown in~\cref{tab:epf_variants}, tracking performance improves as $L_{e}$ increases from 1 to 3 and as $D_e$ increases from 1 to 9, after which the gains become less pronounced. For $r_{\rm mlp}$, using an expansion ratio larger than 1 is beneficial, with the best AUC and PR achieved at $r_{\rm mlp}=4$. In addition, increasing $N_{\rm att}$ from 1 to 3 yields only modest changes under the current low-dimensional embedding setting ($D_e=9$), indicating that additional heads offer limited benefit in this regime.
Overall, when $L_{e}$, $D_{e}$, $N_{\rm att}$, and $r_{\rm mlp}$ are set to 3, 9, 1, and 4, respectively, EPFT-S achieves the best AUC and PR.
This configuration is therefore adopted as the EPF parameter setting for all models in this work.

\input{table/parameter_analysis}

\input{table/temporal_window}

\subsection{Effect of Temporal Window}

We analyze temporal-window extension to assess EPFT's ability to exploit longer event streams under both FF and BF modes.
Starting from the default interval $\Delta T$ between consecutive frames, we progressively extend the window to 2–5$\Delta T$ to exploit a longer temporal context in the event stream.
\cref{tab:t_window} reports the AUC under BF and FF modes, the speed in segments per second (SPS), and the average runtime per segment in milliseconds, with speed and runtime averaged over the BF and FF modes.
The ``Window (ms)'' row gives the actual durations of $\Delta T$--5$\Delta T$ for each dataset.

On FE108, performance gradually decreases as the window extends, suggesting that larger target displacement over longer temporal spans increases localization difficulty.
In contrast, VisEvent benefits from longer temporal context in cluttered scenes, showing improved AUC as the window extends.
COESOT remains stable across window sizes, as its corresponding $\Delta T$ window already contains denser event information for tracking, averaging 91k events compared with 22k and 40k on FE108 and VisEvent, respectively.
For efficiency, EPFT achieves an average speed of 78.2 SPS at $\Delta T$.
Even at 5$\Delta T$, the runtimes on FE108, VisEvent, and COESOT are 22.1, 26.6, and 39.9 ms, respectively, all below the corresponding average window durations of 144.5, 318.5, and 353.5 ms, demonstrating the real-time capability of EPFT even with extended temporal context.

\begin{figure}[t]
	\centering
    \includegraphics[width=0.7\columnwidth]{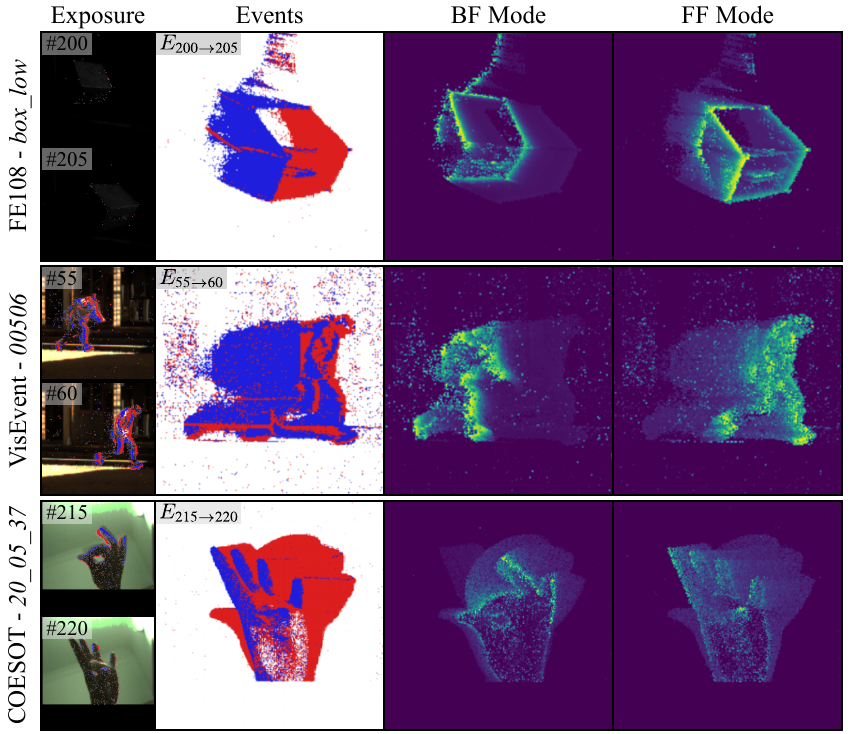}
	\caption{
        EPF adapts focus based on tracking mode, demonstrating its ability to learn task-oriented features.
    } 
	\label{fig:epf_channel_vis}
	\vspace{-8pt}
\end{figure}

To better examine whether the proposed tracker learns discriminative event representations under different tracking modes, we visualize selected channels of the EPF tensor in EPFT under the 5$\Delta T$ setting.
Additional qualitative examples and channel visualizations are provided in the project website.
As shown in~\cref{fig:epf_channel_vis}, EPF aligns well with the tracking objectives under both FF and BF modes, which can be attributed to its learnable nature, enabling it to discover task-optimal features end-to-end.

\subsection{Ablation Study of Modules in EPFT}
\begin{figure}[t]
	\centering
	\includegraphics[width=0.7\columnwidth]{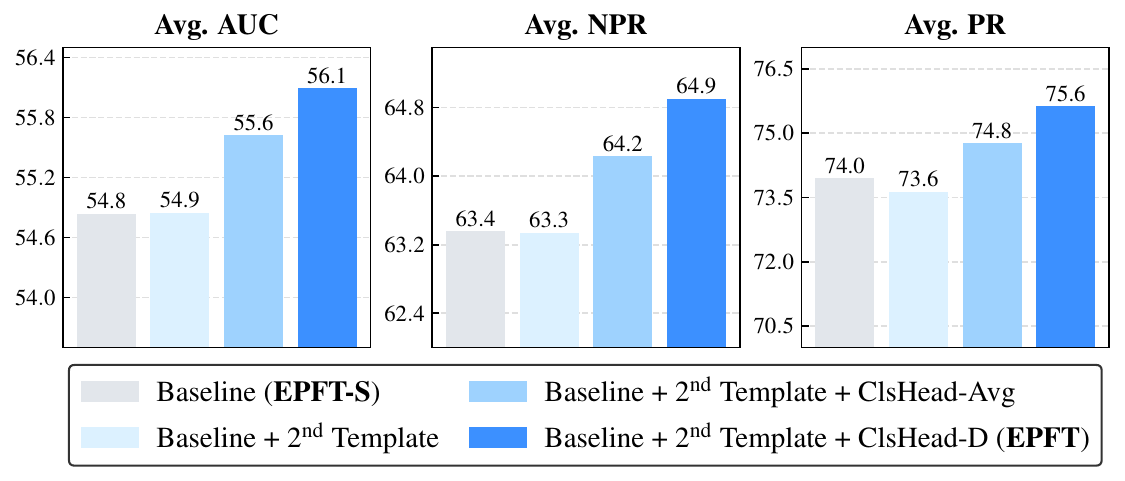}
	\caption{
        Ablation study of EPFT variants with performance measured by average AUC, NPR, and PR across FE108, VisEvent, and COESOT.
    }
	\label{fig:epft_ablation}
	\vspace{-12pt}
\end{figure}

To evaluate the contributions of individual components, we conduct an ablation study, as shown in Fig.~\ref{fig:epft_ablation}, with EPFT-S as the baseline.
We first add a second fixed template, then incorporate a classification branch with two variants: ClsHead-Avg, which uses only enhanced search features with global average pooling, and ClsHead-D (full EPFT), which employs decoder outputs.
Results show that adding the classification head consistently improves average AUC, NPR, and PR across all benchmarks, highlighting the importance of dynamic template updates.
Moreover, the decoder-based ClsHead-D outperforms ClsHead-Avg, indicating that the target-aware decoder embeddings, shared with the bounding box head, are more discriminative and better aligned with localization, yielding superior overall performance.

%% file: table/overall_fe108.tex
\begin{table}[!t]
  \centering
  \caption{State-of-the-Art Comparison on FE108~\cite{Zhang2021ICCV_FE108}}
    \resizebox{0.8\columnwidth}{!}{
    \begin{tabular}{r|c|c|ccc}
    \toprule
    Method & \makecell[c]{Event\\Representation} & Mode  & AUC   & NPR   & PR \\
    \midrule
    ATOM~\cite{Danelljan2019CVPR_ATOM} & Aggregation & BF    & 38.4  & 39.5  & 59.8 \\
    DiMP50~\cite{Bhat2019ICCV_DiMP} & Aggregation & BF    & 39.7  & 40.4  & 61.4 \\
    KYS~\cite{Bhat2020ECCV_KYS} & Aggregation & BF    & 38.7  & 39.8  & 60.0 \\
    KeepTrack~\cite{Mayer2021ICCV_KeepTrack} & Aggregation & BF    & 45.8  & \tcrank{3}{45.3} & 72.4 \\
    ToMP50~\cite{Mayer2022CVPR_ToMP} & Aggregation & BF    & 44.3  & 44.3  & 69.6 \\
    SeqTrack~\cite{Chen2023CVPR_SeqTrack} & Aggregation & BF    & 40.0  & 41.1  & 64.8 \\
    FENet~\cite{Zhang2021ICCV_FE108} & Aggregation & BF    & 52.0  & -     & 82.0 \\
    TransT~\cite{Chen2021CVPR_TransT} & Aggregation & BF    & 52.4  & -     & \tcrank{3}{87.0} \\
    GKB~\cite{Zhu2022NeurIPS_GKB} & Graph & BF    & \tcrank{3}{54.9} & -     & 85.9 \\
    \textbf{EPFT-S (Ours)} & \textbf{EPF} & BF    & \tcrank{2}{62.6} & \tcrank{2}{69.2} & \tcrank{2}{92.5} \\
    \textbf{EPFT (Ours)} & \textbf{EPF} & BF    & \tcrank{1}{63.9} & \tcrank{1}{70.6} & \tcrank{1}{94.4} \\
    \bottomrule
    \end{tabular}%
    }
  \label{tab:fe108}%
  \vspace{-8pt}
\end{table}%

%% file: table/overall_visevent.tex
\begin{table}[!t]
  \centering
  \caption{State-of-the-Art Comparison on VisEvent~\cite{Wang2023TCyber_VisEvent}}
    \resizebox{0.8\columnwidth}{!}{
    \begin{tabular}{r|c|c|ccc}
    \toprule
    Method & \makecell[c]{Event\\Representation} & Mode  & AUC   & NPR   & PR \\
    \midrule
    ATOM~\cite{Danelljan2019CVPR_ATOM} & Aggregation & BF    & 30.3  & 46.8  & 42.5 \\
    DiMP50~\cite{Bhat2019ICCV_DiMP} & Aggregation & BF    & 33.7  & \tcrank{2}{50.6} & 47.4 \\
    KYS~\cite{Bhat2020ECCV_KYS} & Aggregation & BF    & 33.7  & 50.2  & 47.1 \\
    ToMP50~\cite{Mayer2022CVPR_ToMP} & Aggregation & BF    & \tcrank{3}{34.7} & \tcrank{3}{50.5} & \tcrank{3}{47.9} \\
    SeqTrack~\cite{Chen2023CVPR_SeqTrack} & Aggregation & BF    & 28.7  & 44.7  & 41.8 \\
    \textbf{EPFT-S (Ours)} & \textbf{EPF} & BF    & \tcrank{2}{42.8} & 50.1  & \tcrank{2}{57.9} \\
    \textbf{EPFT (Ours)} & \textbf{EPF} & BF    & \tcrank{1}{44.2} & \tcrank{1}{51.8} & \tcrank{1}{59.5} \\
    \midrule
    MDNet~\cite{Nam2016CVPR_MDNet} & Event Frame (RGB) & FF    & 28.0  & -     & 46.0 \\
    ATOM~\cite{Danelljan2019CVPR_ATOM} & Event Frame (RGB) & FF    & 29.1  & -     & 46.2 \\
    DiMP50~\cite{Bhat2019ICCV_DiMP} & Event Frame (RGB) & FF    & 32.2  & -     & 43.4 \\
    KYS~\cite{Bhat2020ECCV_KYS} & Event Frame (RGB) & FF    & 31.3  & -     & 42.4 \\
    Ocean~\cite{Zhang2020ECCV_Ocean} & Event Frame (RGB) & FF    & 27.9  & -     & 40.4 \\
    STARK-S~\cite{Yan2021ICCV_STARK} & Event Frame (RGB) & FF    & 32.7  & -     & 41.8 \\
    TransT~\cite{Chen2021CVPR_TransT} & Event Frame (RGB) & FF    & 32.9  & -     & 47.1 \\
    OSTrack~\cite{Ye2022ECCV_OSTrack} & Event Frame (RGB) & FF    & 34.5  & 41.6  & 50.1 \\
    STNet~\cite{Zhang2022CVPR_STNet} & Spike & FF    & 35.5  & -     & 49.2 \\
    HDETrack~\cite{Wang2024CVPR_EventVOT} & Voxel & FF    & \tcrank{3}{37.3} & \tcrank{3}{44.5} & \tcrank{3}{54.6} \\
    \textbf{EPFT-S (Ours)} & \textbf{EPF} & FF    & \tcrank{2}{43.8} & \tcrank{2}{51.5} & \tcrank{2}{58.8} \\
    \textbf{EPFT (Ours)} & \textbf{EPF} & FF    & \tcrank{1}{45.1} & \tcrank{1}{53.2} & \tcrank{1}{59.9} \\
    \bottomrule
    \end{tabular}%
    }
  \label{tab:visevent}%
  \vspace{-14pt}
\end{table}%

%% file: table/overall_coesot.tex
\begin{table}[t]
  \centering
  \caption{State-of-the-Art Comparison on COESOT~\cite{Tang2026PR_COESOT}}
    \resizebox{0.8\columnwidth}{!}{
    \begin{tabular}{r|c|c|ccc}
    \toprule
    Method & \makecell[c]{Event\\Representation} & Mode  & AUC   & NPR   & PR \\
    \midrule
    ATOM~\cite{Danelljan2019CVPR_ATOM} & Event Frame (RGB) & FF    & 42.1  & 51.3  & 50.4 \\
    DiMP50~\cite{Bhat2019ICCV_DiMP} & Event Frame (RGB) & FF    & \tcrank{3}{53.8} & \tcrank{3}{65.1} & \tcrank{3}{64.8} \\
    PrDiMP50~\cite{Danelljan2020CVPR_PrDiMP} & Event Frame (RGB) & FF    & 47.5  & 57.9  & 57.8 \\
    KYS~\cite{Bhat2020ECCV_KYS} & Event Frame (RGB) & FF    & 42.6  & 52.1  & 52.7 \\
    ToMP50~\cite{Mayer2022CVPR_ToMP} & Event Frame (RGB) & FF    & 46.3  & 56.0  & 55.2 \\
    STARK-S~\cite{Yan2021ICCV_STARK} & Event Frame (RGB) & FF    & 40.8  & 46.1  & 44.5 \\
    TransT~\cite{Chen2021CVPR_TransT} & Event Frame (RGB) & FF    & 45.6  & 54.2  & 54.3 \\
    OSTrack~\cite{Ye2022ECCV_OSTrack} & Event Frame (RGB) & FF    & 50.9  & 61.5  & 61.8 \\
    AiATrack~\cite{Gao2022ECCV_AiATrack} & Event Frame (RGB) & FF    & 50.6  & 59.2  & 59.5 \\
    CEUTrack~\cite{Tang2026PR_COESOT} & Event Frame (RGB) & FF    & 38.9  & 44.0  & 45.3 \\
    HDETrack~\cite{Wang2024CVPR_EventVOT} & Voxel & FF    & 53.1  & 64.5  & 64.1 \\
    FastTrack~\cite{Wang2025arXiv_SlowFast} & Graph\&Event Frame (RGB) & FF    & 49.3  & 59.8  & 59.1 \\
    SlowTrack~\cite{Wang2025arXiv_SlowFast} & Graph\&Event Frame (RGB) & FF    & 51.8  & 62.9  & 62.9 \\
    \textbf{EPFT-S (Ours)} & \textbf{EPF} & FF    & \tcrank{2}{58.9} & \tcrank{2}{70.4} & \tcrank{2}{71.8} \\
    \textbf{EPFT (Ours)} & \textbf{EPF} & FF    & \tcrank{1}{60.5} & \tcrank{1}{72.4} & \tcrank{1}{73.9} \\
    \bottomrule
    \end{tabular}%
    }
  \label{tab:coesot}%
  \vspace{-0.6cm}
\end{table}%

%% file: table/representations.tex
\begin{table}[t]
  \centering
  \caption{Comparison of EPFT-S with Different Event Representations}
    \resizebox{\columnwidth}{!}{
    \begin{threeparttable}
    \begin{tabular}{r|l@{\hspace{2pt}}l@{\hspace{2pt}}c@{\hspace{2pt}}c@{\hspace{2pt}}c@{\hspace{2pt}}c@{\hspace{2pt}}c}
    \toprule
    Representation & Measurement\textsuperscript{\textdagger} & Kernel & ($B_T, D_e$) & Params & \makecell[c]{Latency\textsuperscript{\textdaggerdbl}\\(ms)} & AUC   & PR \\
    \midrule
    TSLTD-EB & Count \{255\} & Linear & (1, 1) & 0     & -     & 43.1  & 65.9 \\
    TSLTD-R & Count \{255\} & Linear (Rise) & (1, 1) & 0     & -     & 52.3  & 83.3 \\
    \textcolor{gray}{TSLTD\textsuperscript{\textsection}}~\cite{Chen2020AAAI_TSLTD} & \textcolor{gray}{Count \{255\}} & \textcolor{gray}{Linear} & \textcolor{gray}{(1, 1)} & \textcolor{gray}{0}     & \textcolor{gray}{-}     & \textcolor{gray}{58.8} & \textcolor{gray}{91.2} \\
    TSLTD~\cite{Chen2020AAAI_TSLTD} & Count \{255\} & Linear & (1, 1) & 0     & 3.92  & 63.0  & 92.9 \\
    \midrule
    Count Image~\cite{Maqueda2018CVPR_EventCount} & Count \{1\} & Constant & (1, 1) & 0     & 3.18  & 62.1  & 93.1 \\
    Time Surface~\cite{Lagorce2017TPAMI_HOTS} & Count \{1\} & Exponential & (1, 1) & 0     & 3.18  & 62.1  & 92.3 \\
    Timestamp Image~\cite{Mitrokhin2018IROS_TimeImage} & Timestamp & Constant & (1, 1) & 0     & 3.41  & 62.7  & 92.5 \\
    Event Frame~\cite{Rebecq2017BMVC_EventFrame} & Polarity \{-1,0,1\} & Constant & (1, 1) & 0     & 3.26  & 61.4  & 92.5 \\
    Event Frame (RGB)~\cite{Wang2023TCyber_VisEvent} & Polarity \{\crule[blue!80]{0.7em}{0.7em},W,\crule[red!80]{0.7em}{0.7em}\} & Constant & (1, 3) & 0     & 4.51  & 61.1  & 91.7 \\
    Aggregation~\cite{Zhang2021ICCV_FE108} & Polarity \{255,127,0\} & Constant & (3, 1) & 0     & 4.57  & \tcrank{2}{63.4} & \tcrank{2}{93.6} \\
    Voxel~\cite{Zhu2019CVPR_Voxel} & Polarity \{-1,0,1\} & Trilinear & (9, 1) & 0     & 3.41  & 62.8  & \tcrank{3}{93.4} \\
    EST~\cite{Gehrig2019ICCV_EST} & Timestamp & \textbf{Learned} & (9, 1) & 10.4k & 4.36  & \tcrank{3}{63.0} & 93.0 \\
    \midrule
    \textbf{EPF (Ours)} & \textbf{Learned} & \textbf{Learned} & (1, 9) & 3.3k  & 3.30  & \tcrank{1}{63.8} & \tcrank{1}{94.2} \\
    \bottomrule
    \end{tabular}%
    \begin{tablenotes}
      \footnotesize
      \item \textsuperscript{\textdagger}Single-value measurements denote the weights of positive and negative events, while three-value measurements indicate the contributions of negative, no, and positive events.
      \item \textsuperscript{\textdaggerdbl}Forward latency of the event embedding module only, averaged over 10 repeated runs.
      \item \textsuperscript{\textsection}Evaluated under the BF mode; all other results are under the FF mode.
    \end{tablenotes}
    \end{threeparttable}
  }
  \label{tab:repre}%
  \vspace{-14pt}
\end{table}%

%% file: table/parameter_analysis.tex
\begin{table}[t]
  \centering
  \caption{Parameter Analysis of Different EPF Configurations}
    \resizebox{0.8\columnwidth}{!}{
    \begin{tabular}{c|ccccc|ccc}
    \toprule
    EPF & $L_e$ & $D_e$ & $N_{\rm att}$ & $r_{\rm mlp}$ & Params & AUC   & NPR   & PR \\
    \midrule
    EPFT-S & 3     & 9     & 1     & 4     & 3303  & \tcrank{1}{63.8} & \tcrank{2}{70.8} & \tcrank{1}{94.2} \\
    \midrule
    \multirow{3}[2]{*}{(A)} & 1     &       &       &       & 1125  & 61.9  & 68.3  & 91.7 \\
          & 2     &       &       &       & 2214  & 63.2  & 69.8  & \tcrank{3}{93.6} \\
          & 4     &       &       &       & 4392  & 62.7  & 69.4  & 93.0 \\
    \midrule
    \multirow{4}[2]{*}{(B)} &       & 1     &       &       & 79    & 57.8  & 63.1  & 87.7 \\
          &       & 3     &       &       & 453   & 62.3  & 69.4  & 92.3 \\
          &       & 6     &       &       & 1554  & 63.1  & 69.9  & \tcrank{2}{93.7} \\
          &       & 12    &       &       & 5700  & 62.4  & 69.2  & 92.8 \\
    \midrule
    (C)   &       &       & 3     &       & 3303  & 62.6  & 68.4  & 93.1 \\
    \midrule
    \multirow{4}[2]{*}{(D)} &       &       &       & 1     & 1764  & 62.5  & 68.8  & 92.9 \\
          &       &       &       & 2     & 2277  & 63.0  & 69.7  & 93.5 \\
          &       &       &       & 6     & 4329  & \tcrank{2}{63.5} & \tcrank{1}{71.0} & 93.6 \\
          &       &       &       & 8     & 5355  & \tcrank{3}{63.3} & \tcrank{3}{70.0} & 93.6 \\
    \bottomrule
    \end{tabular}%
    }
  \label{tab:epf_variants}%
  \vspace{-8pt}
\end{table}%

%% file: table/temporal_window.tex
\begin{table}[t]
  \centering
  \caption{
    AUC, Segments Per Second (SPS), and Runtime of EPFT Under Different Temporal Windows ($\Delta T$--5$\Delta T$)
  }
    \resizebox{0.8\columnwidth}{!}{
    \begin{tabular}{c|c|ccccc}
    \toprule
    Dataset & Metric & $\Delta T$ & 2$\Delta T$ & 3$\Delta T$ & 4$\Delta T$ & 5$\Delta T$ \\
    \midrule
    \multirow{5}[2]{*}{FE108} & Window (ms) & 28.9 & 57.8 & 86.7 & 115.6 & 144.5 \\
          & AUC (BF)    & \tcrank{1}{63.9} & \tcrank{2}{63.2} & \tcrank{3}{60.7} & 56.8  & 55.0 \\
          & AUC (FF)    & \tcrank{1}{63.7} & \tcrank{2}{63.4} & \tcrank{3}{60.5} & 57.9  & 55.8 \\
          & SPS & \tcrank{1}{95.5} & \tcrank{2}{86.0} & \tcrank{3}{67.9} & 59.9  & 53.3 \\
          & Runtime (ms) & \tcrank{1}{10.6}  & \tcrank{2}{12.3}  & \tcrank{3}{16.3}  & 19.4  & 22.1 \\
    \midrule
    \multirow{5}[2]{*}{VisEvent} & Window (ms) & 63.7 & 127.4 & 191.1 & 254.8 & 318.5 \\
          & AUC (BF)    & 44.2  & \tcrank{3}{45.8} & 45.8  & \tcrank{2}{46.2} & \tcrank{1}{46.4} \\
          & AUC (FF)    & 45.1  & 45.7  & \tcrank{1}{46.4} & \tcrank{2}{46.4} & \tcrank{3}{45.9} \\
          & SPS & \tcrank{1}{81.9} & \tcrank{2}{69.3} & \tcrank{3}{60.0} & 54.7  & 51.3 \\
          & Runtime (ms) & \tcrank{1}{14.3}  & \tcrank{2}{18.2}  & \tcrank{3}{21.5}  & 24.3  & 26.6 \\
    \midrule
    \multirow{5}[2]{*}{COESOT} & Window (ms) & 70.7 & 141.4 & 212.1 & 282.8 & 353.5 \\
          & AUC (BF)    & 59.1  & \tcrank{1}{60.4} & \tcrank{2}{60.3} & \tcrank{3}{60.3} & 59.1 \\
          & AUC (FF)    & \tcrank{1}{60.5} & \tcrank{3}{60.0} & 59.8  & \tcrank{2}{60.2} & 59.5 \\
          & SPS & \tcrank{1}{57.3} & \tcrank{2}{45.5} & \tcrank{3}{39.7} & 36.5  & 34.2 \\
          & Runtime (ms) & \tcrank{1}{24.8}  & \tcrank{2}{31.7}  & \tcrank{3}{35.3}  & 38.0  & 39.9 \\
    \bottomrule
    \end{tabular}%
    }
  \label{tab:t_window}%
  \vspace{-12pt}
\end{table}%

%% file: sec/5_conclusion.tex
\section{Conclusion}
\label{sec:conclusion}

In this work, we proposed the EPF, a novel learnable representation for modeling irregular event data.
By unifying raw events into a structured and stackable representation, EPF enables end-to-end optimization of event features and effectively captures rich spatiotemporal patterns inherent in event streams.
Integrated into the proposed EPFT tracker, EPF establishes a direct and efficient connection between raw event streams and target state prediction, while remaining flexible across different tracking objectives.
Extensive experiments on multiple challenging event-based tracking benchmarks demonstrated that EPFT consistently outperformed state-of-the-art methods, validating the effectiveness of the proposed EPF representation.
Beyond event-based tracking, future work could explore the application of EPF in other event-driven tasks.
We strongly believe that this work paves the way for further advancements in event-based vision.